\documentclass[letterpaper,10pt,conference]{ieeeconf}
\IEEEoverridecommandlockouts
\usepackage{times}
\usepackage[T1]{fontenc}
\usepackage{amsmath,amssymb}
\usepackage{booktabs}
\usepackage{graphicx}
\usepackage{microtype}
\usepackage{xcolor}
\definecolor{arxivLink}{HTML}{0F4C81}
\usepackage[bookmarks=true,colorlinks=true,linkcolor=arxivLink,citecolor=arxivLink,urlcolor=arxivLink,pdfauthor={Sreevatsank Kadaveru, Ushasi Ghosh, Dinesh Bharadia},pdftitle={ReCaP: Resumable Code as Policy with On-Demand LLM Recovery}]{hyperref}

\newcommand{\manuscriptdir}{./}
\newcommand{\figdir}{./figures/}
\IfFileExists{hybridagent/arxiv/01-introduction.tex}{%
  \renewcommand{\manuscriptdir}{hybridagent/arxiv/}%
  \renewcommand{\figdir}{hybridagent/arxiv/figures/}%
}{}

\definecolor{recapDyn}{HTML}{0F766E}
\definecolor{recapPerc}{HTML}{1D4ED8}
\definecolor{recapExec}{HTML}{D97706}
\newcommand{\cswatch}[1]{\textcolor{#1}{\rule[0.05ex]{0.65em}{0.65em}}}

\title{ReCaP: Resumable Code as Policy with On-Demand LLM Recovery}
\author{%
  \authorblockN{Sreevatsank Kadaveru}
  \authorblockA{University of California San Diego\\
    \href{mailto:skadaveru@ucsd.edu}{\texttt{skadaveru@ucsd.edu}}}
  \and
  \authorblockN{Ushasi Ghosh}
  \authorblockA{University of California San Diego\\
    \href{mailto:ughosh@ucsd.edu}{\texttt{ughosh@ucsd.edu}}}
  \and
  \authorblockN{Dinesh Bharadia}
  \authorblockA{University of California San Diego\\
    \href{mailto:dineshb@ucsd.edu}{\texttt{dineshb@ucsd.edu}}}
}

\providecommand{\citep}{\cite}

\begin{document}
\maketitle
\thispagestyle{plain}
\pagestyle{plain}

\begin{abstract}
Current paradigms for robotic manipulation impose a fundamental scaling bottleneck: embedding large language models (LLMs) directly in the control loop provides strong fault resilience, yet ties inference cost linearly to routine steps and task repetitions, whereas compiled Code-as-Policy (CaP) eliminates runtime inference overhead at the cost of fragility under unexpected mid-episode disturbances. We present ReCaP (\emph{Resumable Code as Policy}), a hybrid control architecture that fundamentally changes the scaling law of agentic robot control, shifting runtime inference from growing linearly with task repetitions to scaling with the fault dynamics of the environment. ReCaP executes compiled CaP under a zero-token coded monitor (CaM) and summons an on-demand LLM recovery agent only when an upset threatens execution. Reliable, code-edit-free recovery is enabled by three complementary mechanisms: (i)~the ReCaP Coding Standard (RCS), which externalizes program state and defines phase contracts for mid-episode resumption, (ii)~multilevel specialized skill discovery extending ASPIRE across execution, monitoring, and recovery, and (iii)~an explicit hand-back instruction that prevents full-episode agent takeover. We evaluate ReCaP on roboSEUBench, a multi-simulator benchmark of 38 physically plausible single-event upsets, and validate real-world recovery on a physical 7-DoF xArm7 testbed. Under single-event upsets, ReCaP Hybrid lifts task success to 62\%, substantially outperforming compiled CaP baselines while cutting nominal runtime output token consumption by $11.5\times$ relative to a Direct Agent and keeping cost growth shallow under rising upset rates to rapidly amortize upfront synthesis across repeated deployments.
\end{abstract}

\section{Introduction}

Robotics is increasingly shifting toward agentic control frameworks, where a large language model (LLM) provides generalist reasoning and uses classical robotics control algorithms as tools. This paradigm has shown significant promise, combining robust performance with transparent operation. Two main approaches have emerged: Code-as-Policy (CaP), in which an LLM generates programmatic policies that encode task logic and invoke these control tools~\citep{liang2023cap, lu2026aspire}, and the Direct Agent approach, which embeds the LLM directly in the control loop to call control tools as needed to achieve a desired outcome~\citep{huang2022innermonologue}.

\begin{figure}[!t]
\centering
\includegraphics[width=\columnwidth]{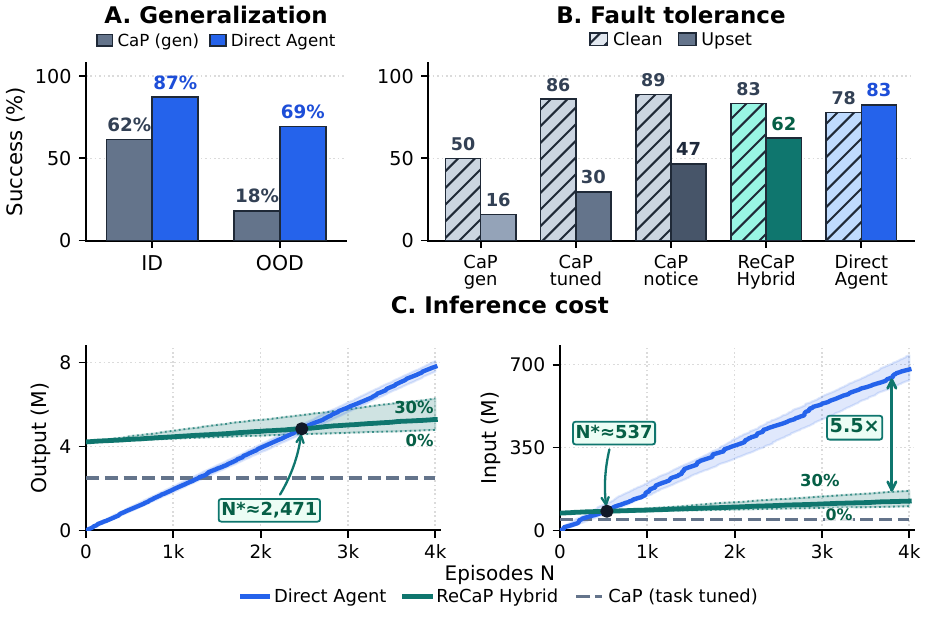}
\caption{\textbf{Generalization, fault tolerance, and inference cost scaling.}
\textbf{A.}~Success rate on seen in-distribution (ID) and unseen out-of-distribution (OOD) tasks, comparing a general compiled Code-as-Policy program (\texttt{CaP (gen)}) against an online LLM-in-the-loop controller (\texttt{Direct Agent}).
\textbf{B.}~Success on nominal (\emph{Clean}) and perturbed (\emph{Upset}) trials across compiled baselines (general, per-task tuned, and warning-prompted \texttt{CaP}), \texttt{ReCaP Hybrid}, and \texttt{Direct Agent} (Sec.~\ref{sec:transfer_eval}).
\textbf{C.}~Cumulative output and input tokens (in millions) over $N$ episodes, including upfront development cost. Solid curves show 10\% upset prevalence, shaded bands span 0--30\%, and markers ($N^*$) denote break-even points with \texttt{Direct Agent}.}
\label{fig:motivation}
\end{figure}

By keeping the LLM in the loop, Direct Agent control generalizes better and demonstrates stronger failure resilience than CaP (Figure~\ref{fig:motivation}). However, these benefits come at a steep token cost. Because fundamentally the Direct Agent incurs inference costs throughout execution, token consumption grows with execution length and scales linearly with task repetitions. In contrast, CaP pays a fixed upfront cost for code generation and incurs zero additional operational cost. Fundamentally, neither paradigm translates well to the real world, where robots must operate in dynamic environments, handle failures reliably, and remain economical to run.

An ideal solution would combine the best of both worlds: handling repetitive tasks efficiently with code while invoking an agent only when a fault occurs or an unfamiliar situation arises. Designing such a hybrid system, however, is not trivial. It must reliably detect consequential faults to trigger an LLM intervention, and once the fault is resolved, seamlessly hand control back to the code so the standard task can resume.

We propose ReCaP (\emph{Resumable Code as Policy}), a hybrid architecture that monitors CaP execution, detects faults, and summons an on-demand LLM recovery agent only when an upset occurs. ReCaP achieves this through specialized skills and a set of code design principles, termed the \emph{ReCaP Coding Standard} (RCS), that enable clean intervention and hand-back of control to CaP after repair (Fig.~\ref{fig:architecture}). By decoupling LLM inference from routine execution, this design fundamentally changes the scaling law of agentic control: inference cost no longer grows linearly with task repetitions, but instead scales with the real-world dynamics of the environment. To build these capabilities, we adapt ASPIRE's skill discovery framework to acquire recovery skills (Fig.~\ref{fig:motivation}C). Finally, we introduce roboSEUBench, a comprehensive single-event upset benchmark for evaluating performance under realistic, physically plausible faults.

\section{Related Work}
\label{sec:related}

\textbf{Robot control and monitoring.}
Online LLM controllers such as SayCan, Inner Monologue, and VoxPoser ground actions in affordances, scene feedback, or spatial value maps~\cite{ahn2022saycan,huang2022innermonologue,huang2023voxposer}, but per-step inference is costly on routine behavior. Code as Policies, ProgPrompt, and ASPIRE avoid this overhead by compiling control, assertions, and reusable skills into code~\cite{liang2023cap,singh2023progprompt,lu2026aspire}, yet remain brittle to unanticipated faults. Monitoring and escalation share this trade-off: DoReMi, AHA, and KnowNo rely on continuous VLM or LLM inference to detect failures or trigger help~\cite{guo2024doremi,duan2025aha,ren2023knowno}, whereas Code-as-Monitor compiles visual checks, AESOP pairs a fast anomaly detector with LLM fallback selection~\cite{zhou2025codeasmonitor,sinha2024aesop}, and RoC pauses execution at predefined critical trigger points to invoke a reasoning agent for progress review and repair~\cite{cen2026reasoning}. ReCaP runs both nominal control and monitoring as compiled code, incurring zero LLM cost on routine steps and invoking the LLM only when an unexpected fault occurs, rather than relying on continuous supervision, predefined checkpoints, or fixed fallback selection. To supply all three capabilities, ReCaP extends ASPIRE's offline discovery loop to learn execution, monitoring, and repair skills together (Sec.~\ref{sec:skill_discovery}).

\textbf{Fault recovery and task resumption.}
When a fault occurs, REFLECT plans corrections from execution histories and RoboRepair generates program continuations from traces~\cite{liu2023reflect,schlesinger2024roborepair}, whereas AgentChord compiles recovery branches to rejoin the nominal task graph~\cite{xu2026agentchord}. Similarly, DiMuRe routes faults through a diagnosis-guided, three-tier escalation hierarchy, but escalation is one-directional: once invoked, there is no hand-back and the LLM takes over the remainder of execution~\cite{yi2026dimure}. Yet synthesizing new plans or continuations forgoes reusing verified policy code, precompiled branches cover only anticipated faults, and one-directional takeover forfeits the efficiency of compiled execution. ReCaP instead invokes an LLM at runtime to diagnose unexpected faults and locally repair the scene or adjust exposed policy parameters, leaving the remaining compiled policy intact. Resuming cleanly then depends on what the repair achieved. Unlike crash-only software that resets to a single restart path~\cite{candea2003crashonly}, or planners requiring explicit resume hints~\cite{banerjee2020recoveries} and VLM-guided behavior-tree edits~\cite{ahmad2025unified}, ReCaP draws on design-by-contract and state-driven execution~\cite{hoare1969axiomatic,meyer1992applying,nilsson1994teleoreactive,colledanchise2018behavior}. After handoff, the runtime refreshes shared state and automatically resumes the furthest phase whose precondition holds and postcondition remains unmet (Sec.~\ref{sec:rcs}), preserving completed physical progress while freeing the LLM to focus solely on fixing the fault.

\textbf{Evaluating fault recovery.}
LIBERO, LIBERO-PRO, and the COLOSSEUM benchmark task transfer and robustness to static variations in tasks, instructions, objects, and environments~\cite{liu2023libero,zhou2025liberopro,pumacay2024colosseum}, RoboFail, LIBERO-RECOVER, and RoboRecover test failure explanation or completion from intermediate failure states~\cite{liu2023reflect,liu2026liberorecover,li2026roborecover}, and LIBERO-Disturb introduces mid-episode perturbations confined to a single simulator~\cite{yi2026dimure}. However, reset-time perturbations do not test mid-episode disruptions, single-simulator suites limit cross-domain evaluation, and evaluating recovery in isolation misses the counterfactual of whether the base policy would self-recover without intervention. roboSEUBench injects controlled mid-execution upsets across five simulators and pairs clean and perturbed runs (Sec.~\ref{sec:benchmark}). Comparing assisted against unassisted runs under identical upsets directly isolates when escalation rescues a task, when it interrupts successful self-recovery, and how much inference it costs (Sec.~\ref{sec:hb_evaluation}).
\section{ReCaP Architecture}
\label{sec:system}

\begin{figure*}[t]
\centering
\includegraphics[width=0.90\textwidth]{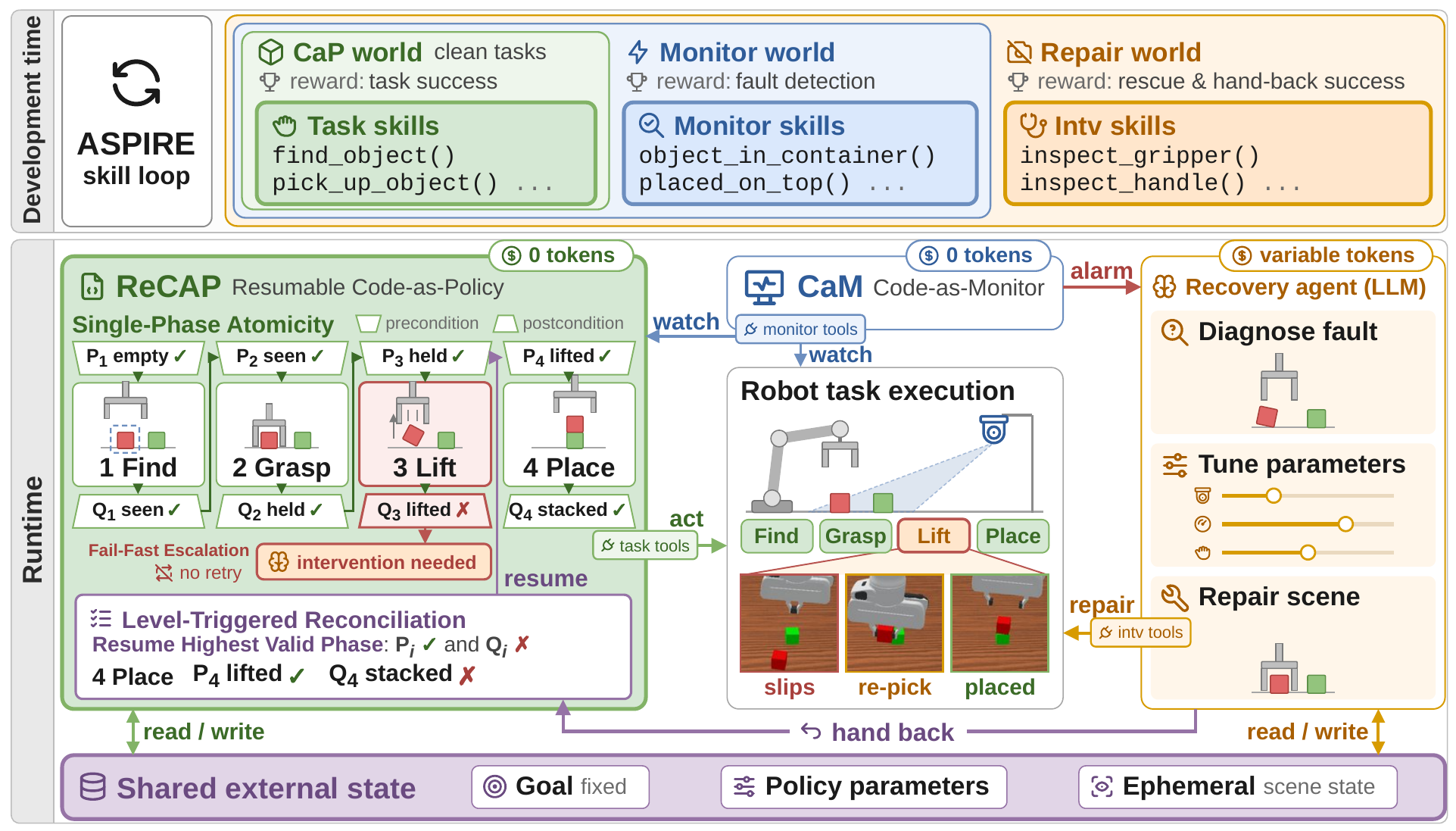}
\vspace{-4pt}
\caption{\textbf{ReCaP development-time skill discovery and runtime execution.}
\textbf{Top (Development time):} An offline ASPIRE loop runs across three levels of increasing scope (CaP world, Monitor world, and Repair world) to discover reusable task, monitoring, and intervention skills (Sec.~\ref{sec:skill_discovery}).
\textbf{Bottom (Runtime):} Compiled Code-as-Policy (CaP) executes atomic phases defined by preconditions $P_i$ and postconditions $Q_i$ at zero token cost, supervised by Code-as-Monitor (CaM). When the cube slips during Lift ($Q_3$ fails), fail-fast escalation halts execution without retries and summons the LLM recovery agent. The agent diagnoses the fault, repairs the scene (re-picking the cube) and/or tunes policy parameters in the shared external state without code edits, and hands back control. Level-Triggered Reconciliation then evaluates postconditions top-down to resume at the highest valid phase ($P_i$ satisfied and $Q_i$ unmet), skipping completed phases (Sec.~\ref{sec:rcs}).}
\label{fig:architecture}
\end{figure*}

As illustrated in Fig.~\ref{fig:architecture}, ReCaP consists of three runtime components. First, a compiled Code-as-Policy (CaP) program implements the main task logic and executes robot tools at zero runtime token cost. Second, a compiled Code-as-Monitor (CaM) program observes tool calls and scene feedback, also at zero runtime token cost, and raises an alarm when an unexpected fault threatens task completion. Third, an on-demand LLM recovery agent is summoned only upon escalation to diagnose the fault, repair the state, and return control to CaP. Together, these components absorb unexpected upsets while keeping LLM intervention as brief and infrequent as possible.

We achieve this through three complementary mechanisms: (i)~the ReCaP Coding Standard (RCS), which specifies how compiled programs pause, accept external repairs, and resume cleanly without online code edits (Sec.~\ref{sec:rcs}); (ii)~offline multilevel specialized skill discovery, which supplies tailored tools to CaP, CaM, and the recovery agent (Sec.~\ref{sec:skill_discovery}); and (iii)~an explicit runtime hand-back directive to the recovery agent to fix only what is needed and return control promptly to CaP. As Sec.~\ref{sec:hb_evaluation} shows, pairing resumable code with this instruction is essential for preventing unnecessary agent takeover and keeping token costs low.

\subsection{ReCaP Coding Standard (RCS)}
\label{sec:rcs}

An intervention may alter the scene, the robot, or controller settings. The ReCaP Coding Standard specifies four structural rules that allow the host to pause execution, let an LLM modify the physical environment or robot calibration, and jump directly to a valid task phase without rewriting code or crashing (we denote unstructured, non-RCS scripts as Flat).

\textbf{Single-phase atomicity.}
Every phase function $f_i$ must be re-entrant to support interruption and re-entry, adhering to the Single Responsibility Principle (SRP) so that each phase produces one verifiable physical effect. Before acting, $f_i$ verifies its entry precondition $P_i(O_t)$, and before returning, it confirms its physical effect via postcondition $Q_i(O_{t+1})$. In the StackCube example of Fig.~\ref{fig:architecture}, Find begins with an empty gripper ($P_1$) and confirms that the target is visible ($Q_1$). From there, Grasp requires a localized target ($P_2$) and verifies that the cube is held ($Q_2$), while Lift expects a held cube ($P_3$) and confirms its elevation ($Q_3$). Finally, Place assumes a lifted cube ($P_4$) and checks the final stacking ($Q_4$) before returning.

\textbf{Externalized program state.}
Policy state is maintained externally by the runtime, and it does not have private local variables or hardcoded constants, giving the recovery agent full visibility and control to restore the program to a valid state before resuming. The shared external state is
\begin{equation*}
O_t = (I, B_t, \Theta_t).
\end{equation*}
It comprises (i)~\emph{Task Intent} $I$, containing immutable specifications such as the task description, target, and destination; (ii)~\emph{Ephemeral Scene State} $B_t$, holding current detections, object handles, and 3D poses that are refreshed whenever motion or a disturbance invalidates them; and (iii)~\emph{Policy Parameters and Calibration} $\Theta_t$, including camera selection, grasp or joint offsets, and joint limits. The runtime exposes checked interfaces, termed \emph{policy seams}, for updating $\Theta_t$, and accepted updates persist after control returns to code (Fig.~\ref{fig:architecture}, bottom center).

\textbf{Fail-fast escalation.}
Hidden retry loops that mask hardware or perception faults are prohibited. Whenever a precondition fails, a tool raises an error, or a postcondition is unmet (such as the cube slipping during Lift in Fig.~\ref{fig:architecture}), the phase halts immediately at an inter-call boundary and emits structured telemetry for CaM and the runtime.

\textbf{Level-triggered reconciliation.}
When the recovery agent returns control, or when the runtime ends a summons upon reaching its tool-call budget, the runtime refreshes $O_t$ and runs the deterministic reconciler $\rho(O_t)$ (Check scene in Fig.~\ref{fig:architecture}). It evaluates phase postconditions in reverse order,
\begin{equation*}
Q_N \to \cdots \to Q_1.
\end{equation*}
If $Q_N$ holds, the goal is complete. Otherwise, execution resumes at the highest valid phase whose precondition $P_i$ is satisfied and whose postcondition $Q_i$ is unmet. After a grasp loss, an empty gripper routes execution back to acquisition. Figure~\ref{fig:architecture} illustrates the complementary case in which the recovery agent re-picks the slipped cube before handing back: top-down checking finds Place unmet ($P_4$ and $Q_4$ false) and Lift valid ($P_3$ satisfied, $Q_3$ unmet), skipping completed phases 1--2 to resume directly at Lift from refreshed bindings.

\subsection{Multilevel Specialized Skill Discovery}
\label{sec:skill_discovery}

\begin{table*}[t]
\centering
\caption{Taxonomy of single-event upsets in roboSEUBench.}
\label{tab:roboseubench}
\scriptsize
\renewcommand{\arraystretch}{0.88}
\setlength{\tabcolsep}{3pt}
\begin{tabular*}{\textwidth}{@{\extracolsep{\fill}}l l p{.42\textwidth} c c l@{}}
\toprule
Domain & Category (Kinds) & Representative single-event upsets & Persistence & Onset & Severity \\
\midrule
Perception
  & Perm.\ Sensor (4) & Camera extrinsic/depth offset, lens occlusion, defocus & L & R, M & L0--L3 \\
  & Lighting (4) & Illumination step, cast shadow, glare/backlight, color shift & C, L & R, M & L0--L3 \\
  & Sensor/Det.\ Fault (3) & Frozen stream, implausible depth, detection drop/mis-ID & O, L & M & L0--L3 \\
\midrule
Execution
  & Perm.\ Hardware (2) & Joint calibration offset, stuck/biased gripper encoder & L & R, M & L0--L3 \\
  & Grasp/Motion (4) & In-hand knock-out, in-hand twist, grasp slip, arm bump & O & M & L0--L3 \\
\midrule
Dynamic Environments
  & Point Upsets (7) & Target/destination displacement, topple, deform & O, L & M & L0--L3 \\
  & Continuous Motion (4) & Target/destination drift, oscillation, evasive target/destination & C & R, M & L0--L3 \\
  & Scene Complexity (6) & Crowding, path blocker/reblock, occupied destination, lookalikes & L & R, M & L0--L3 \\
  & Moving Distractors (4) & Crossing distractor, hand intrusion, ambient movers & C & R, M & L0--L3 \\
\bottomrule
\end{tabular*}\par\smallskip
\parbox{\textwidth}{\scriptsize
Persistence codes are O (one-time), C (continuous or sustained over a window), and L (lasting until episode end).
Onset codes are R (reset) and M (mid-episode). Ambient background motion uses L0 only.}
\end{table*}

\begin{figure*}[t]
\centering
\includegraphics[width=0.96\textwidth]{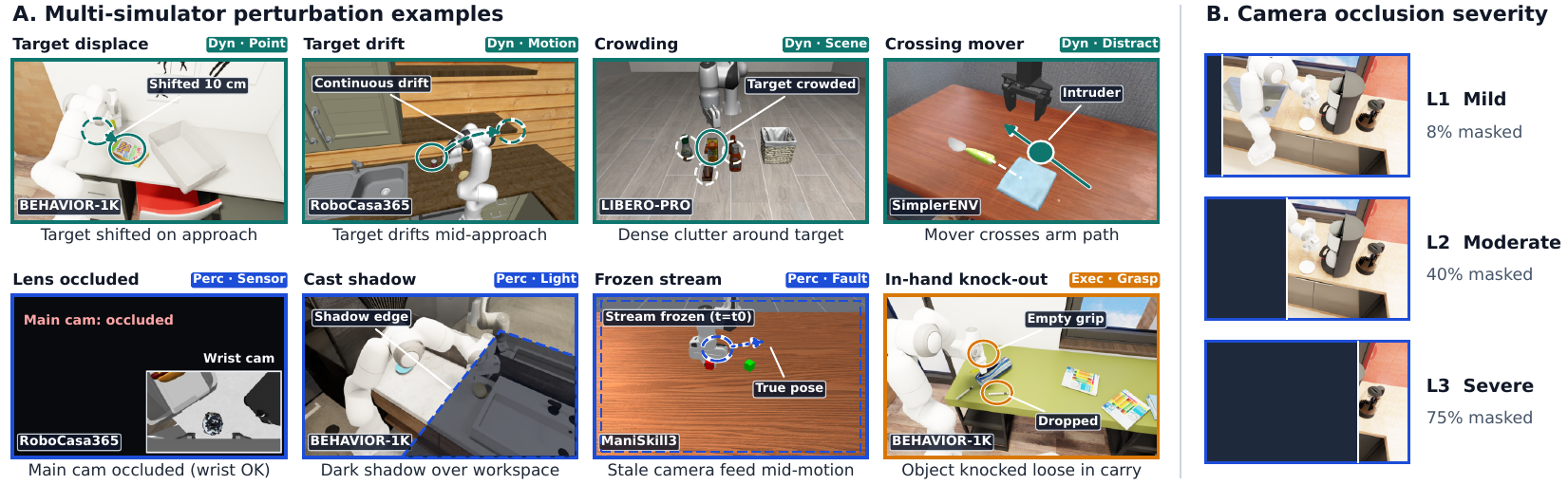}
\vspace{-4pt}
\caption{\textbf{Multi-simulator upset examples and severity scaling in roboSEUBench (Sec.~\ref{sec:benchmark}).}
\textbf{A.}~Representative single-event upsets across all five supported simulators (BEHAVIOR-1K, RoboCasa365, LIBERO-PRO, SimplerENV, and ManiSkill3), color-coded by domain (Table~\ref{tab:roboseubench}): \cswatch{recapDyn}~\textcolor{recapDyn}{\textbf{Dynamic Environments}}, \cswatch{recapPerc}~\textcolor{recapPerc}{\textbf{Perception}} and \cswatch{recapExec}~\textcolor{recapExec}{\textbf{Execution}}. Top-right badges indicate domain and category, overlays highlight displaced targets, motion trajectories, and fault states, and the lens occlusion tile includes an inset of the intact wrist-camera view.
\textbf{B.}~Perturbation severity scaling illustrated for camera occlusion on a BEHAVIOR-1K scene, progressing from L1 (Mild, 8\% masked) to L2 (Moderate, 40\% masked) and L3 (Severe, 75\% masked).}
\label{fig:collage}
\end{figure*}
Skills are core, reusable capabilities that encode procedural knowledge of how to act in the world. By abstracting common perception, actuation, and verification routines, they allow an agent to bypass trial-and-error exploration and guesswork, improving both task performance and execution efficiency. Rather than relying on a single monolithic toolset, we equip CaP, CaM, and the recovery agent with role-specific skills discovered offline by adapting ASPIRE's iterative \emph{actor--verifier} loop~\cite{lu2026aspire} across three nested development environments (CaP world $\subset$ Monitor world $\subset$ Repair world; Fig.~\ref{fig:architecture}, top). Across multiple rounds of execution, debugging, and refinement, an \emph{actor} agent proposes potentially transferable skills from rollout traces, while a \emph{verifier} agent evaluates those proposals against each level's objective before promoting validated routines into the shared library.

In level~0 discovery (CaP world), we discover task skills just as in ASPIRE, scoring proposals by task completion across randomized clean rollouts. The offline coder then composes these validated routines, such as target localization, grasping, and stacking primitives, into RCS-compliant phases. Once the task skill library is built, level~1 discovery (Monitor world) targets read-only monitoring skills (MonSkills) that inspect robot and environment state through available sensors to flag harmful conditions leading to task failure. Here, CaP traces collected from clean and perturbed roboSEUBench runs (Sec.~\ref{sec:benchmark}), including skill telemetry and tool-call logs, serve as the subject of study, analogous to the manipulation task at level~0. Because many disturbances still leave a task feasible, we judge alarms strictly against the paired \emph{unassisted CaP outcome} on the same task, randomized initialization, and upset: a \emph{true summons} flags an episode where unassisted CaP would fail, whereas a \emph{false summons} flags one where unassisted CaP would succeed or self-recover unaided. The true-positive rate ($\mathrm{TPR}$) is the fraction of unassisted failures flagged, the false-negative rate is
\begin{equation*}
\mathrm{FNR} = 1 - \mathrm{TPR},
\end{equation*}
and the false-positive rate ($\mathrm{FPR}$) is the fraction of unassisted successes flagged. Level~1 discovery and validation-set CaM selection score candidates by maximizing
\begin{equation*}
R_1 = \mathrm{TPR} - \mathrm{FPR},
\end{equation*}
rewarding true summonses while penalizing both missed failures and false alarms (Sec.~\ref{sec:mon_evaluation}).

In level~2 discovery (Repair world), we discover intervention skills (IntvSkills) for the recovery agent under transient and persistent faults, targeting reliable repair and hand-back upon escalation. To measure whether an intervention genuinely helps rather than adding overhead or disrupting a self-recovering run, we again pair every hybrid rollout with its matched unassisted CaP rollout. Letting $\mathcal{F}_{\mathrm{CaP}}$ denote episodes where unassisted CaP fails, $\mathcal{S}_{\mathrm{CaP}}^{\mathrm{sum}}$ denote episodes where unassisted CaP succeeds yet receives a false summons, and $\mathcal{S}_{\mathrm{Hyb}}$ and $\mathcal{F}_{\mathrm{Hyb}}$ denote hybrid successes and failures, we compute \emph{fault rescue} and \emph{false-alarm harm} as
\begin{equation*}
\mathrm{Rescue} = \frac{|\mathcal{S}_{\mathrm{Hyb}} \cap \mathcal{F}_{\mathrm{CaP}}|}{|\mathcal{F}_{\mathrm{CaP}}|}, \qquad
\mathrm{Harm} = \frac{|\mathcal{F}_{\mathrm{Hyb}} \cap \mathcal{S}_{\mathrm{CaP}}^{\mathrm{sum}}|}{|\mathcal{S}_{\mathrm{CaP}}^{\mathrm{sum}}|},
\end{equation*}
and score level~2 proposals by the net objective
\begin{equation*}
R_2 = \mathrm{Rescue} - \mathrm{Harm}.
\end{equation*}
Fault rescue captures the share of otherwise failing episodes recovered through intervention, whereas harm captures how often an unnecessary summons disrupts an episode that CaP would have completed unaided.

Skill access follows each role's permissions: CaM pairs MonSkills with CaP's read-only perception skills so monitoring remains side-effect-free, while the recovery agent combines IntvSkills with CaP's perception and motion skills. Crucially, the recovery agent acts through the same checked tools and externalized state $O_t$ to repair the scene or update policy parameters before returning control through $\rho(O_t)$. Enforcing this shared state and verification interface lets the runtime confirm an intervention's physical effect and preserve accepted policy-seam adjustments across subsequent phases.
\section{roboSEUBench}
\label{sec:benchmark}

\begin{figure*}[t]
\centering
\includegraphics[width=0.98\textwidth]{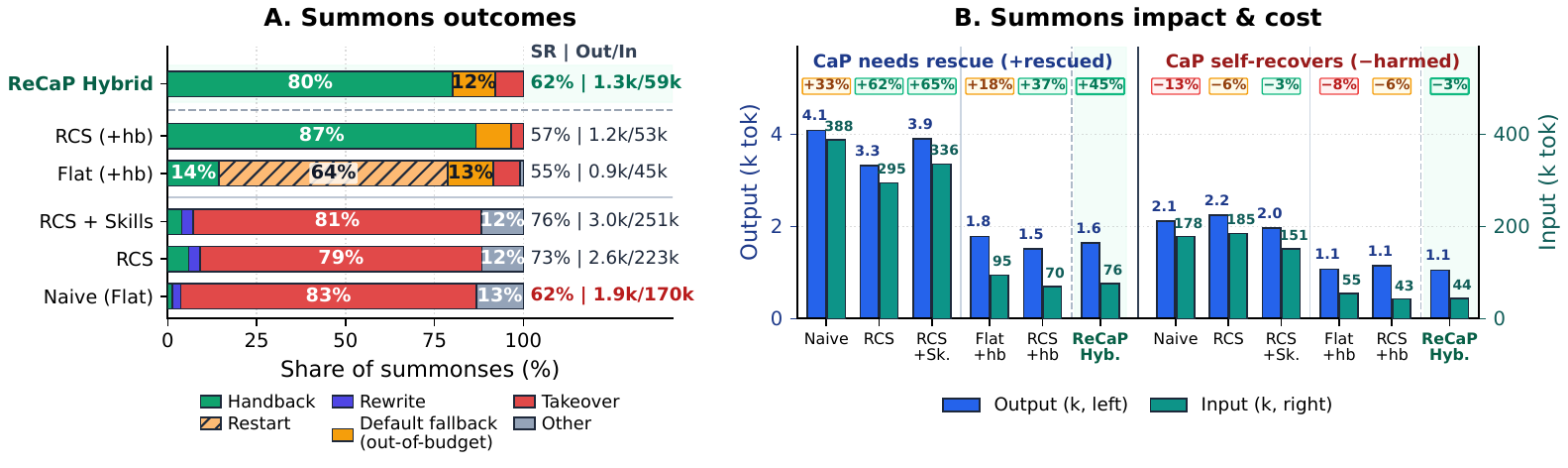}
\vspace{-4pt}
\caption{\textbf{Summons exit modes, fault rescue, and false-alarm harm across hybrid configurations (Sec.~\ref{sec:hb_evaluation}).}
Configurations progress from unstructured \texttt{Naive (Flat)} code to \texttt{ReCaP Hybrid}, which combines RCS, specialized skills (\texttt{+Sk.}), and an explicit hand-back instruction (\texttt{+hb}).
\textbf{A.}~Share of summonses by exit mode: mid-episode Handback, full-task Restart, runtime code Rewrite, Default fallback (10-call budget exhausted), full-episode Takeover, and Other. Right-hand columns report overall episode success rate (SR) and mean output/input tokens per episode (Out/In).
\textbf{B.}~Mean output (left axis) and input (right axis) tokens per summoned episode, grouped by whether paired unassisted CaP fails (\emph{CaP needs rescue}) or succeeds (\emph{CaP self-recovers}), with \texttt{ReCaP Hybrid} shaded. Top callouts report fault rescue ($+$rescued, share of unassisted failures recovered) and false-alarm harm ($-$harmed, share of summoned self-recovering episodes disrupted; Sec.~\ref{sec:skill_discovery}).}
\label{fig:intervention}
\end{figure*}

To evaluate fault detection, resumable hand-back, and token scaling under realistic disturbances, we introduce roboSEUBench (\emph{Single-Event Upset Benchmark for Robotics}). Its taxonomy organizes 38 physically plausible single-event upsets across 9 categories spanning 3 domains (Perception, Execution, and Dynamic Environments), separating upset domain from onset, persistence, and severity (Table~\ref{tab:roboseubench}). A one-time event can leave a lasting physical effect, such as when a carried object falls onto the table, whereas a persistent impairment like lens occlusion degrades every subsequent tool call until the controller adapts its policy parameters. These two regimes place contrasting demands on recovery under a common single-upset protocol.

Every upset enforces a causal phase condition: for instance, grasp loss triggers only while the robot is holding an object, and object topple applies only before the grasp. We inject a single upset during an applicable phase and score task completion over the resulting trajectory, paired against a clean control run sharing the same task and randomized initialization without injection. Severity L0 denotes harmless nuisances used to probe unnecessary alarms, while L1--L3 vary the magnitude or duration of the upset, as illustrated for camera occlusion in Fig.~\ref{fig:collage}B.

roboSEUBench provides a common tool interface across five simulators: LIBERO-PRO, SimplerENV, ManiSkill3, RoboCasa365, and photorealistic BEHAVIOR-1K~\cite{zhou2025liberopro,li2024simpler,tao2025maniskill3,nasiriany2026robocasa365,li2023behavior1k} (Fig.~\ref{fig:collage}A).
\section{Evaluations}
\label{sec:evaluation}

We separate offline development from online runtime deployment. During development, DeepSeek V4.1-Flash (763B parameters, \texttt{xhigh} thinking) synthesizes CaP and CaM and serves as both the actor and verifier across all three levels of ASPIRE skill discovery (Sec.~\ref{sec:skill_discovery}). A large model is essential at this stage so that the discovery loop produces reliable code and transferable skills. Initial CaP synthesis takes about 150~minutes per task, averaging roughly 30 rounds of debugging and refinement, with RCS guidelines supplied in the prompt for both policy synthesis and skill discovery. The resulting skill library is reused across deployments, making development a one-time upfront cost.

Base task skill discovery and tool tuning are performed on 32 in-distribution (ID) tasks spanning the five simulators in Sec.~\ref{sec:benchmark}. Because code synthesis, skill discovery, and tool tuning occur on these tasks, ID scores naturally overstate generalization, while unseen out-of-distribution (OOD) tasks excluded from development better reflect realistic performance. MonSkills and IntvSkills are discovered via the same loop on 8 upset types from roboSEUBench across the 32 ID tasks (ID upsets), using their respective role objectives (Sec.~\ref{sec:skill_discovery}). Unseen upsets within the same categories in Table~\ref{tab:roboseubench} are designated as near-OOD SEUs, while upsets from different categories are far-OOD SEUs.

At runtime, online LLM inference (including both Direct Agent and the recovery agent) uses Qwen3.8-27B. The recovery agent runs with \texttt{low} thinking effort unless noted otherwise and is capped at a budget of 10 tool calls per summons, automatically returning control to CaP through the reconciler once the budget is reached (Sec.~\ref{sec:rcs}). Below, we examine generalization, fault tolerance, and cost scaling (Sec.~\ref{sec:transfer_eval}), how RCS and instructed hand-back shape intervention behavior (Sec.~\ref{sec:hb_evaluation}), coded versus LLM-based monitoring (Sec.~\ref{sec:mon_evaluation}), and how runtime costs scale with upset arrival rate (Sec.~\ref{sec:runtime_evaluation}) and thinking effort (Sec.~\ref{sec:effort_evaluation}).

\subsection{Fault Tolerance and Cost Scaling}
\label{sec:transfer_eval}

\begin{figure*}[t]
\centering
\includegraphics[width=\textwidth]{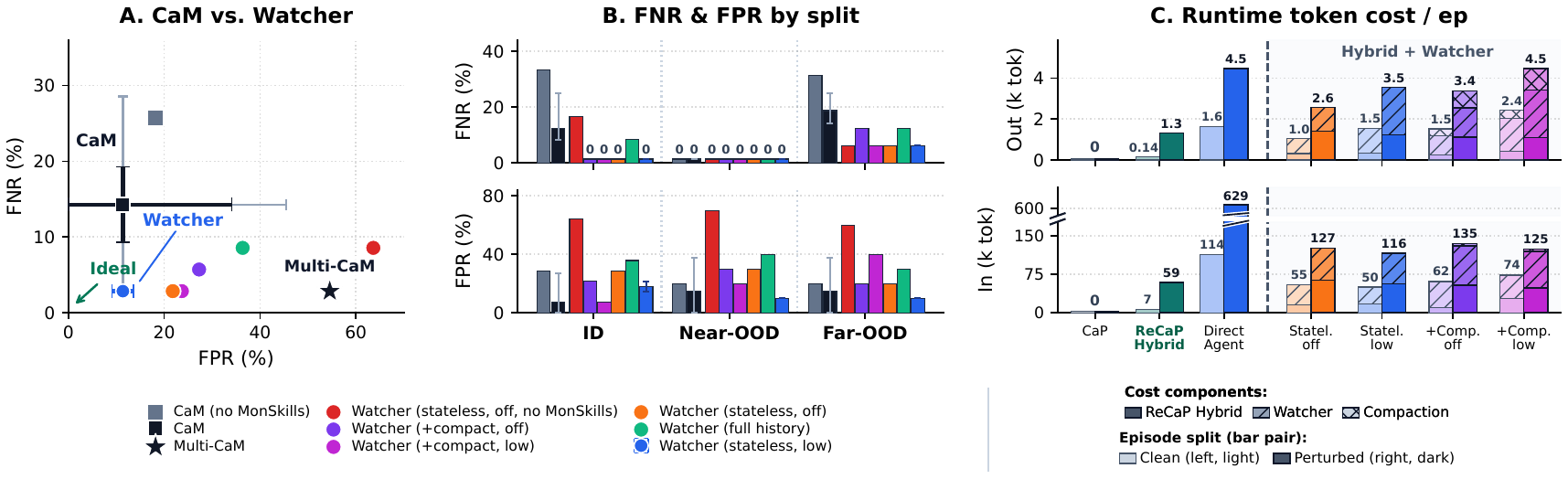}
\vspace{-4pt}
\caption{\textbf{Monitor alarm trade-offs and runtime token cost (Sec.~\ref{sec:mon_evaluation}).}
\textbf{A.}~Outcome-based FPR versus FNR across coded CaM variants ($\blacksquare$), parallel Multi-CaM ($\bigstar$), and LLM Watcher variants ($\bullet$), using the shared legend. The labeled CaM marker reports the median across synthesis runs (inner bars show the interquartile range, outer whiskers show the full range), the labeled Watcher marker reports the mean and range for stateless \texttt{low}, and the arrow points toward the ideal $(0, 0)$ corner. Watcher (stateless, \texttt{off}) and Watcher (+compact, \texttt{low}) coincide at $(22.7\%, 2.9\%)$ and are slightly offset horizontally for legibility.
\textbf{B.}~Outcome-based FNR (top) and FPR (bottom) across ID, near-OOD, and far-OOD splits, sharing the Panel~A legend. CaM bars show medians with interquartile ranges, and clean successes contribute to each split's FPR reference.
\textbf{C.}~Mean runtime output (top) and input (bottom, broken axis) tokens per episode, in thousands, comparing base controllers against ReCaP Hybrid paired with Watcher variants (\texttt{Statel.} = stateless, \texttt{+Comp.} = compacting). In each pair, the left light bar is clean and the right dark bar is perturbed, with fill patterns separating ReCaP Hybrid, Watcher, and Compaction tokens.}
\label{fig:monitor}
\end{figure*}

Revisiting Fig.~\ref{fig:motivation}, we compare three compiled CaP baselines against Direct Agent and ReCaP Hybrid. On unseen OOD tasks, Direct Agent succeeds 69\% of the time compared to 18\% for CaP (gen) (Fig.~\ref{fig:motivation}A), and Fig.~\ref{fig:motivation}B shows a similar advantage under single-event upsets. To interpret these compiled baselines clearly, we first distinguish how each CaP variant is built.

CaP (gen) runs a single debug-and-refine loop across all ID tasks to produce one general, reusable policy, whereas CaP (task tuned) runs a dedicated loop for each individual task (both using the same discovered base skills). In practice, CaP (task tuned) is rarely a realistic deployment option: per-task trial-and-error iteration is impractical in most real-world settings and does not scale across tasks, whereas CaP (gen) can be developed once in a sandbox and reused.

Building on CaP (task tuned), CaP (notice) also receives a general warning that the environment may change, along with examples of ID upsets, encouraging more defensive, conservative code. This notice lifts upset success from 30\% to 47\% (Fig.~\ref{fig:motivation}B), yet deterministic compiled code remains rigid and cannot recover reliably from unfamiliar disturbances, particularly far-OOD upsets, where its success drops to 20\% (Fig.~\ref{fig:thinking}A).

ReCaP Hybrid, by contrast, lifts upset success to 62\%, substantially outperforming all CaP baselines and closing much of the gap to Direct Agent (83\%) at a fraction of the token cost (Fig.~\ref{fig:motivation}B--C). Letting compiled code handle routine steps and summoning the LLM only on faults shifts inference economics from scaling linearly with task volume to scaling with the need for intervention. At 10\% upset prevalence, these recurring savings break even with upfront development costs at roughly 2,470 episodes in output tokens (Fig.~\ref{fig:motivation}C).

\subsection{Effect of RCS on Hand-Back Behavior}
\label{sec:hb_evaluation}

To understand how ReCaP Hybrid keeps individual interventions inexpensive, we compare Flat and RCS-structured code with and without an explicit hand-back instruction (Fig.~\ref{fig:intervention}). When CaP encounters a fault and transfers control to the recovery agent, the agent should ideally repair only the disturbed state and return control promptly so CaP can finish the task. In practice, however, Naive Hybrid, built on Flat code, takes over full task execution in 83\% of summonses or attempts to debug and rewrite the policy at runtime (Fig.~\ref{fig:intervention}A), because unstructured scripts offer no checked entry point for mid-episode re-entry. Such takeovers and rewrites consume substantial tokens and fail to scale (Fig.~\ref{fig:intervention}B).

Forcing hand-back without a supportive code structure also fails: without resumable phase contracts, the recovery agent restarts the task from phase zero in 64\% of summonses to comply with the directive (Fig.~\ref{fig:intervention}A). Conversely, using RCS alone without a hand-back instruction still leaves the agent defaulting to full takeover in 79\% of summonses. Only when RCS is paired with an explicit hand-back instruction do the code structure and directive work together: ReCaP Hybrid returns control to a named mid-episode phase in 80\% of summonses, cutting overall episode token cost by 29\% in output and 65\% in input relative to Naive Hybrid (Fig.~\ref{fig:intervention}A--B).

Measured by the paired fault-rescue and false-alarm harm metrics from Sec.~\ref{sec:skill_discovery}, pairing RCS with specialized skills also improves summons quality: ReCaP Hybrid rescues 45\% of unassisted CaP failures (more than any other instructed hand-back configuration) while harming only 3\% of summoned self-recovering episodes, compared to 13\% under Naive Hybrid (Fig.~\ref{fig:intervention}B). False summonses also consume fewer tokens than true summonses, reflecting that those episodes require less to no physical repair.

\subsection{Code-as-Monitor vs.\ LLM Watcher}
\label{sec:mon_evaluation}

\begin{figure}[t]
\centering
\includegraphics[width=\columnwidth]{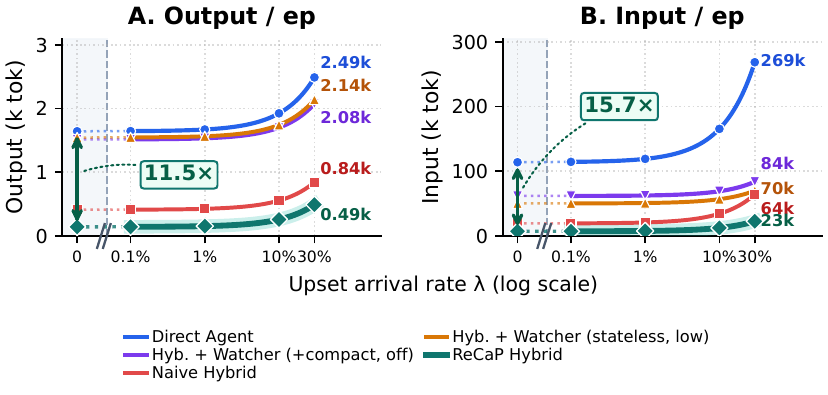}
\vspace{-4pt}
\caption{\textbf{Runtime token cost versus upset arrival rate $\lambda$ (Sec.~\ref{sec:runtime_evaluation}).}
\textbf{A.}~Mean runtime output tokens and \textbf{B.}~mean input tokens per episode, in thousands (excluding upfront synthesis), comparing \texttt{ReCaP Hybrid} (shading shows spread across synthesized CaMs) against \texttt{Naive Hybrid}, \texttt{Hybrid + Watcher} variants, and \texttt{Direct Agent}. The shaded left region shows nominal execution ($\lambda = 0$), while positive upset rates follow a logarithmic scale.}
\label{fig:arrival}
\end{figure}

Structured hand-back bounds the cost of each summons, and the monitor that decides when to summon is equally critical. In ReCaP, the monitor bridges compiled CaP and on-demand LLM recovery by supervising execution for potentially harmful states (whether caused by capability limits, scenario difficulty, or SEUs) and escalating when help is needed. Not every disturbance in roboSEUBench is harmful: cluttered scenes, ambient movers, lighting changes, or partial occlusions that leave relevant visual cues visible often allow CaP to succeed unaided. Because a missed detection leaves a failing episode without rescue, whereas a false alarm only adds bounded intervention cost, minimizing outcome-based FNR is the primary objective and lowering FPR is secondary (both defined in Sec.~\ref{sec:skill_discovery}).

Alongside zero-token CaM, we evaluate an LLM-based monitor baseline called the Watcher, running Qwen3.8-27B. Equipped with MonSkills, the Watcher runs after every motion call given its objective, the task goal, and before-and-after scene images. The stateless variant observes the inputs and outputs of the 10 most recent tool calls, the full-history variant retains all prior tool calls, past verdicts, and tool outputs, and Watcher (+compact) summarizes its history whenever the context reaches 8,000 tokens. On each check, the Watcher has a budget of three read-only calls using CaP's perception skills and, where enabled, MonSkills.

Figure~\ref{fig:monitor} compares CaM against Watcher variants across history modes, MonSkills, and \texttt{off} versus \texttt{low} thinking effort. In detection accuracy, Watchers markedly outperform CaM: the stateless Watcher at \texttt{low} effort lowers pooled FNR from about 14\% for the median CaM to 3\%, while also achieving the lowest FPR among Watchers across ID, near-OOD, and far-OOD splits (Fig.~\ref{fig:monitor}A--B). However, this sensitivity comes at a steep recurring cost (Fig.~\ref{fig:monitor}C): Watchers consume 1.0k--2.4k output tokens per episode even on clean runs, matching or exceeding Direct Agent's 1.6k clean output cost and reintroducing linear token scaling with task execution, in stark contrast to zero-token CaM. History compaction does not eliminate this overhead, as summary tokens offset output savings and leave gains only on input tokens (Fig.~\ref{fig:monitor}C). We therefore adopt CaM for ReCaP Hybrid.

From a practical deployment standpoint, CaM exhibits substantial variance across independent code-generation runs, whereas the stateless Watcher shows a tight spread (Fig.~\ref{fig:monitor}A). Because one cannot tell prior to deployment whether a single synthesized CaM is strong or weak, we report the median CaM as representative. Where missed failures are especially costly, a practical workaround is to run several synthesized CaMs in parallel (Multi-CaM) and escalate on any alarm. As shown in Fig.~\ref{fig:monitor}A, Multi-CaM cuts median FNR from 14.3\% to 2.9\% while raising FPR to 54.5\%, trading extra false alarms for stronger fault coverage while keeping monitoring completely token-free. Across variants, MonSkills consistently lower both FNR and FPR, and higher thinking effort lowers FPR at added token cost.
\subsection{Token Cost vs.\ SEU Arrival Rate}
\label{sec:runtime_evaluation}

\begin{figure}[!t]
\centering
\includegraphics[width=\columnwidth]{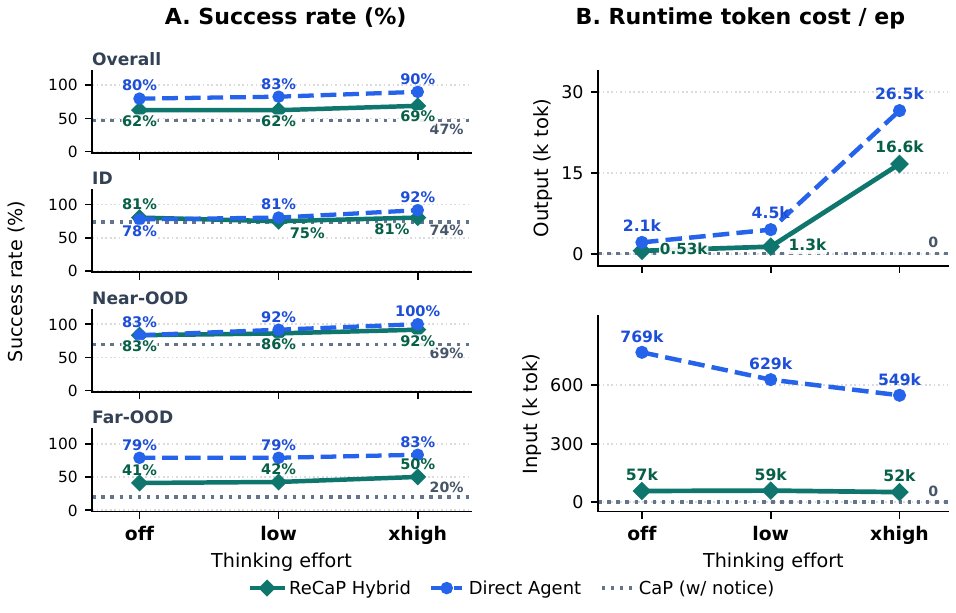}
\vspace{-4pt}
\caption{\textbf{Effect of test-time thinking effort in single-upset trials (Sec.~\ref{sec:effort_evaluation}).}
\textbf{A.}~Task success rate (\%) across \texttt{off}, \texttt{low}, and \texttt{xhigh} reasoning effort, reported overall and across ID, near-OOD, and far-OOD upset splits. Curves compare \texttt{ReCaP Hybrid} against \texttt{Direct Agent} and the effort-invariant \texttt{CaP (w/ notice)} reference (dotted horizontal line).
\textbf{B.}~Corresponding mean runtime output (top) and input (bottom) tokens per episode, in thousands, sharing the Panel~A legend.}
\label{fig:thinking}
\end{figure}

With CaM fixed as our zero-token monitor, Fig.~\ref{fig:arrival} examines how runtime token cost scales with upset intensity under a Poisson arrival rate $\lambda$. At $\lambda = 0$, corresponding to a nominal workspace with little to no faults, ReCaP Hybrid reduces runtime token consumption by $11.5\times$ in output tokens and $15.7\times$ in input tokens relative to Direct Agent. This highlights ReCaP's pay-for-what-you-use advantage: ReCaP Hybrid spends tokens only on episodes that trigger a summons, whereas Direct Agent makes model calls even during nominal execution and pays for every routine step. Even as upset prevalence rises to $\lambda = 30\%$, ReCaP Hybrid's token cost grows much more slowly, reaching only 0.49k output tokens per episode compared to 2.49k for Direct Agent (Fig.~\ref{fig:arrival}A).

\subsection{Effect of Thinking Effort on Recovery}
\label{sec:effort_evaluation}

\begin{figure}[!t]
\centering
\includegraphics[width=\columnwidth]{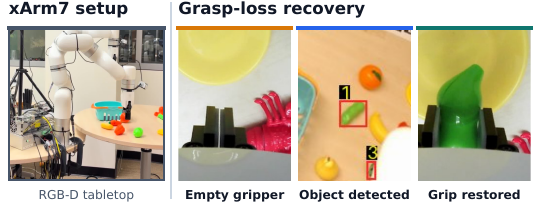}
\vspace{-4pt}
\caption{\textbf{Physical xArm7 grasp-loss recovery (Sec.~\ref{sec:physical_testbed}).}
\textbf{Left:}~7-DoF xArm7 tabletop setup on the RoboNEST testbed. \textbf{Right:}~Closed-loop recovery sequence following a mid-transport knock-out, showing the wrist-camera view of the empty gripper (\emph{Empty gripper}), ego camera re-localization of the dropped target (\emph{Object detected}, box~1), and wrist-camera confirmation after re-grasping (\emph{Grip restored}).}
\label{fig:physical}
\end{figure}

Finally, Fig.~\ref{fig:thinking} varies test-time thinking effort (\texttt{off}, \texttt{low}, \texttt{xhigh}) to examine whether additional reasoning improves recovery across perturbation splits. In ReCaP Hybrid, thinking effort governs only the recovery agent when summoned, while CaP and CaM execute the same deterministic code across all conditions. In contrast, Direct Agent applies this effort to every model call throughout the episode. Escalating effort from \texttt{off} to \texttt{xhigh} yields only modest recovery gains, lifting ReCaP Hybrid's overall success rate from 62\% to 69\% (concentrated in near-OOD and far-OOD upsets), while triggering a steep $10$--$30\times$ surge in output tokens (from 0.53k to 16.6k for ReCaP Hybrid, Fig.~\ref{fig:thinking}A--B). Given these diminishing returns on reasoning tokens, we adopt \texttt{low} thinking effort for ReCaP Hybrid.

Notably, CaP (w/ notice) achieves near-LLM performance on the ID faults for which it was shown examples, yet drops to 20\% on far-OOD upsets, further highlighting the rigidity and limited generalization of compiled policies.
\section{Physical Testbed}
\label{sec:physical_testbed}

To verify that ReCaP's model-free perception and motion interface transfers beyond simulation, we demonstrate real-world recovery on our physical RoboNEST testbed~\cite{robonest2026} using a 7-DoF xArm7 equipped with wrist-mounted and external ego cameras. As shown in Fig.~\ref{fig:physical}, we evaluate closed-loop fault recovery by intentionally knocking the target object (peas) out of the gripper after grasping. Upon escalation, the system detects the empty gripper in the wrist view, re-localizes the dropped target on the tabletop from the external view, and executes a closed-loop re-grasp. Beyond this grasp-loss demonstration, we also replicate and test 12 SEUs from roboSEUBench on the physical testbed.
\section{Discussion}
\label{sec:discussion}

ReCaP makes LLM intervention a bounded, on-demand component of repeated robotic execution. Under the ReCaP Coding Standard, a brief local repair restores the preconditions required for compiled CaP to finish the task, while accepted policy-parameter updates keep persistent compensations in effect after hand-back. When an impairment demands repeated diagnosis or continuous replanning beyond exposed policy parameters, sustained Direct Agent control can justify the additional inference cost, and our persistent-upset results highlight where that trade-off becomes decisive.

End-to-end deployment cost depends jointly on the monitor and the recovery policy. Frequent false summonses can erode runtime savings even under zero-token checks, while LLM-based monitoring consumes tokens even when CaP would complete the task unaided. Evaluating alarms against unassisted task outcomes and separating net fault rescue from false-alarm harm are therefore essential alongside nominal success rates. Across the evaluated workloads, checked hand-back under RCS enables ReCaP Hybrid to leverage on-demand reasoning for upset recovery while reusing compiled code for routine execution.

\bibliographystyle{IEEEtran}
\bibliography{\manuscriptdir references}

\begin{thebibliography}{10}
\providecommand{\url}[1]{#1}
\csname url@rmstyle\endcsname
\providecommand{\newblock}{\relax}
\providecommand{\bibinfo}[2]{#2}
\providecommand\BIBentrySTDinterwordspacing{\spaceskip=0pt\relax}
\providecommand\BIBentryALTinterwordstretchfactor{4}
\providecommand\BIBentryALTinterwordspacing{\spaceskip=\fontdimen2\font plus
\BIBentryALTinterwordstretchfactor\fontdimen3\font minus \fontdimen4\font\relax}
\providecommand\BIBforeignlanguage[2]{{%
\expandafter\ifx\csname l@#1\endcsname\relax
\typeout{** WARNING: IEEEtran.bst: No hyphenation pattern has been}%
\typeout{** loaded for the language `#1'. Using the pattern for}%
\typeout{** the default language instead.}%
\else
\language=\csname l@#1\endcsname
\fi
#2}}

\bibitem{liang2023cap}
J.~Liang, W.~Huang, F.~Xia, P.~Xu, K.~Hausman, B.~Ichter, P.~Florence, and A.~Zeng, ``Code as policies: Language model programs for embodied control,'' in \emph{Proceedings of the IEEE International Conference on Robotics and Automation}, 2023, arXiv:2209.07753.

\bibitem{lu2026aspire}
R.~Lu, Y.~Wu, E.~Kou, H.~Lin, L.~Fu, W.~Xiao, A.~Mandlekar, \emph{et~al.}, ``{ASPIRE}: Agentic {/Skills} discovery for robotics,'' \emph{arXiv:2607.00272}, 2026.

\bibitem{huang2022innermonologue}
W.~Huang, F.~Xia, T.~Xiao, H.~Chan, J.~Liang, \emph{et~al.}, ``Inner monologue: Embodied reasoning through planning with language models,'' in \emph{Conference on Robot Learning}, 2022, arXiv:2207.05608.

\bibitem{ahn2022saycan}
M.~Ahn, A.~Brohan, N.~Brown, Y.~Chebotar, O.~Cortes, \emph{et~al.}, ``Do as {I} can, not as {I} say: Grounding language in robotic affordances,'' in \emph{Conference on Robot Learning}, 2022, arXiv:2204.01691.

\bibitem{huang2023voxposer}
W.~Huang, C.~Wang, R.~Zhang, Y.~Li, J.~Wu, and F.-F. Li, ``{VoxPoser}: Composable {3D} value maps for robotic manipulation with language models,'' in \emph{Conference on Robot Learning}, 2023.

\bibitem{singh2023progprompt}
I.~Singh, V.~Blukis, A.~Mousavian, A.~Goyal, D.~Xu, J.~Tremblay, D.~Fox, J.~Thomason, and A.~Garg, ``{ProgPrompt}: Generating situated robot task plans using large language models,'' in \emph{IEEE International Conference on Robotics and Automation}, 2023, arXiv:2209.11302.

\bibitem{guo2024doremi}
Y.~Guo, Y.-J. Wang, L.~Zha, and J.~Chen, ``{DoReMi}: Grounding language model by detecting and recovering from plan-execution misalignment,'' in \emph{IEEE/RSJ International Conference on Intelligent Robots and Systems}, 2024, arXiv:2307.00329.

\bibitem{duan2025aha}
J.~Duan, W.~Pumacay, N.~Kumar, Y.~R. Wang, S.~Tian, W.~Yuan, R.~Krishna, D.~Fox, A.~Mandlekar, and Y.~Guo, ``{AHA}: A vision-language-model for detecting and reasoning over failures in robotic manipulation,'' in \emph{International Conference on Learning Representations (ICLR)}, 2025.

\bibitem{ren2023knowno}
A.~Z. Ren, A.~Dixit, A.~Bodrova, S.~Singh, S.~Tu, N.~Brown, P.~Xu, L.~Takayama, F.~Xia, J.~Varley, Z.~Xu, D.~Sadigh, A.~Zeng, and A.~Majumdar, ``Robots that ask for help: Uncertainty alignment for large language model planners,'' in \emph{Conference on Robot Learning (CoRL)}, 2023.

\bibitem{zhou2025codeasmonitor}
E.~Zhou, Q.~Su, C.~Chi, Z.~Zhang, Z.~Wang, T.~Huang, L.~Sheng, and H.~Wang, ``{Code-as-Monitor}: Constraint-aware visual programming for reactive and proactive robotic failure detection,'' in \emph{Proceedings of the IEEE/CVF Conference on Computer Vision and Pattern Recognition}, 2025, arXiv:2412.04455.

\bibitem{sinha2024aesop}
R.~Sinha, A.~Elhafsi, C.~Agia, M.~Foutter, E.~Schmerling, and M.~Pavone, ``Real-time anomaly detection and reactive planning with large language models,'' in \emph{Robotics: Science and Systems}, 2024, arXiv:2407.08735.

\bibitem{cen2026reasoning}
Z.~Cen, C.~Tang, F.~Liu, W.~Mi, W.~Hao, J.~Xu, D.~Huang, Y.~Tang, X.~Cui, T.~Li, \emph{et~al.}, ``Reasoning on call: Efficient agentic robot control for long-horizon robot manipulation,'' \emph{arXiv preprint arXiv:2611.26341}, 2026.

\bibitem{liu2023reflect}
Z.~Liu, A.~Bahety, and S.~Song, ``{REFLECT}: Summarizing robot experiences for failure explanation and correction,'' in \emph{Conference on Robot Learning}, ser. Proceedings of Machine Learning Research, vol. 229, 2023, pp. 3468--3484.

\bibitem{schlesinger2024roborepair}
C.~Schlesinger, A.~Guha, and J.~Biswas, ``Creating and repairing robot programs in open-world domains,'' \emph{arXiv preprint arXiv:2410.18893}, 2024.

\bibitem{xu2026agentchord}
S.~Xu, R.~Jin, H.~Zhou, B.~Yue, G.~Qiao, Y.~Tai, Y.~Deng, K.~Jia, and G.~Liu, ``From reaction to anticipation: Proactive failure recovery through agentic task graph for robotic manipulation,'' in \emph{Proceedings of Robotics: Science and Systems}, 2026.

\bibitem{yi2026dimure}
R.~Yi, Y.~Wu, H.~Zhang, P.~Dai, Z.~Gao, J.~Chen, and C.~Sun, ``{DiMuRe}: Diagnosis-guided multilevel recovery for robotic task execution,'' \emph{arXiv preprint arXiv:2611.04226}, 2026.

\bibitem{candea2003crashonly}
G.~Candea and A.~Fox, ``Crash-only software,'' in \emph{Proceedings of the Ninth Workshop on Hot Topics in Operating Systems (HotOS)}, 2003.

\bibitem{banerjee2020recoveries}
S.~Banerjee, A.~Daruna, D.~Kent, W.~Liu, J.~Balloch, A.~Jain, A.~Krishnan, M.~A. Rana, H.~Ravichandar, B.~Shah, N.~Shrivatsav, and S.~Chernova, ``Taking recoveries to task: Recovery-driven development for recipe-based robot tasks,'' in \emph{Robotics Research}, ser. Springer Proceedings in Advanced Robotics, vol.~20.\hskip 1em plus 0.5em minus 0.4em\relax Springer, 2022, pp. 593--609.

\bibitem{ahmad2025unified}
F.~Ahmad, H.~Ismail, J.~Styrud, M.~Stenmark, and V.~Krueger, ``A unified framework for real-time failure handling in robotics using vision-language models, reactive planner and behavior trees,'' in \emph{IEEE International Conference on Automation Science and Engineering (CASE)}, 2025.

\bibitem{hoare1969axiomatic}
C.~A.~R. Hoare, ``An axiomatic basis for computer programming,'' \emph{Communications of the ACM}, vol.~12, no.~10, pp. 576--580, 583, 1969.

\bibitem{meyer1992applying}
B.~Meyer, ``Applying design by contract,'' \emph{Computer}, vol.~25, no.~10, pp. 40--51, 1992.

\bibitem{nilsson1994teleoreactive}
N.~J. Nilsson, ``Teleo-reactive programs for agent control,'' \emph{Journal of Artificial Intelligence Research}, vol.~1, pp. 139--158, 1994.

\bibitem{colledanchise2018behavior}
M.~Colledanchise and P.~{\"O}gren, \emph{Behavior Trees in Robotics and {AI}: An Introduction}.\hskip 1em plus 0.5em minus 0.4em\relax CRC Press, 2018.

\bibitem{liu2023libero}
B.~Liu, Y.~Zhu, C.~Gao, Y.~Feng, Q.~Liu, Y.~Zhu, and P.~Stone, ``{LIBERO}: Benchmarking knowledge transfer for lifelong robot learning,'' in \emph{Advances in Neural Information Processing Systems}, 2023, arXiv:2306.03310.

\bibitem{zhou2025liberopro}
X.~Zhou, Y.~Xu, G.~Tie, Y.~Chen, G.~Zhang, D.~Chu, P.~Zhou, and L.~Sun, ``{LIBERO-PRO}: Towards robust and fair evaluation of vision-language-action models beyond memorization,'' \emph{arXiv:2510.03827}, 2025.

\bibitem{pumacay2024colosseum}
W.~Pumacay, I.~Singh, J.~Duan, R.~Krishna, J.~Thomason, and D.~Fox, ``{THE COLOSSEUM}: A benchmark for evaluating generalization for robotic manipulation,'' in \emph{Robotics: Science and Systems (RSS)}, 2024.

\bibitem{liu2026liberorecover}
L.~Liu, Z.~Bao, L.~Zhang, Z.~Song, W.~Yang, Y.~Zhuang, S.~Tao, W.~Liu, C.~Jia, and H.~Lu, ``{LIBERO-RECOVER}: Beyond task success towards failure recovery in robotic manipulation models,'' \emph{arXiv preprint arXiv:2609.05178}, 2026.

\bibitem{li2026roborecover}
Y.~Li, C.~Zhao, Z.~Wang, J.~Wang, C.~Shao, Y.~Lin, H.~Shen, and J.~Zhang, ``{RoboRecover}: Benchmarking robot policy recovery under execution deviations,'' \emph{arXiv preprint arXiv:2609.28952}, 2026.

\bibitem{li2024simpler}
X.~Li, K.~Hsu, J.~Gu, O.~Mees, K.~Pertsch, \emph{et~al.}, ``Evaluating real-world robot manipulation policies in simulation,'' in \emph{Proceedings of the 8th Conference on Robot Learning}, ser. Proceedings of Machine Learning Research, vol. 270, 2025, pp. 3705--3728.

\bibitem{tao2025maniskill3}
S.~Tao, F.~Xiang, A.~Shukla, Y.~Qin, X.~Hinrichsen, \emph{et~al.}, ``{ManiSkill3}: {GPU} parallelized robotics simulation and rendering for generalizable embodied {AI},'' in \emph{Robotics: Science and Systems}, 2025, arXiv:2410.00425.

\bibitem{nasiriany2026robocasa365}
S.~Nasiriany, S.~Nasiriany, A.~Maddukuri, and Y.~Zhu, ``{RoboCasa365}: A large-scale simulation framework for training and benchmarking generalist robots,'' \emph{arXiv:2603.04356}, 2026.

\bibitem{li2023behavior1k}
C.~Li, R.~Zhang, J.~Wong, C.~Gokmen, S.~Srivastava, R.~Mart\'{i}n-Mart\'{i}n, C.~Wang, \emph{et~al.}, ``{BEHAVIOR-1K}: A benchmark for embodied {AI} with 1,000 everyday activities and realistic simulation,'' in \emph{Proceedings of the 6th Conference on Robot Learning}, ser. Proceedings of Machine Learning Research, vol. 205, 2023, pp. 80--93.

\bibitem{robonest2026}
S.~Kadaveru, U.~Ghosh, and D.~Bharadia, ``Demo: {RoboNEST}: Robotics networked edge systems testbed for physical {AI},'' in \emph{Proceedings of the 32nd Annual International Conference on Mobile Computing and Networking (MobiCom '26)}.\hskip 1em plus 0.5em minus 0.4em\relax Austin, TX, USA: ACM, 2026.

\end{thebibliography}
\end{document}